\documentclass{article}

\usepackage{iclr2027_conference,times}

\usepackage{amsmath,amsfonts,bm}

\def\eqref#1{equation~\ref{#1}}
\def\1{\bm{1}}

\DeclareMathAlphabet{\mathsfit}{\encodingdefault}{\sfdefault}{m}{sl}
\SetMathAlphabet{\mathsfit}{bold}{\encodingdefault}{\sfdefault}{bx}{n}

\usepackage{url}

\usepackage{amsmath}
\usepackage{amssymb}
\usepackage{amsfonts}
\usepackage{bm}
\usepackage{mathtools}

\usepackage{wrapfig}
\usepackage{graphicx}
\usepackage{booktabs}
\usepackage{caption}
\usepackage{wrapfig}
\usepackage{multirow}
\usepackage{makecell}
\usepackage{enumitem}
\usepackage[table]{xcolor}
\definecolor{oursgray}{gray}{0.94}

\colorlet{red}{black}
\colorlet{orange}{black}
\usepackage{algorithm}
\usepackage{algpseudocode}
\definecolor{cvprblue}{rgb}{0.21,0.49,0.74}
\usepackage[breaklinks,colorlinks,citecolor=cvprblue]{hyperref}

\usepackage{xcolor}
\usepackage{microtype}
\newcommand{\yes}{\ding{51}}
\newcommand{\no}{\ding{55}}
\usepackage{pifont}

\title{StableCtrl: Residual Optimal Control for One-Step Image Editing}

\author{
\textbf{Yuhao Wang}$^{1}$ \quad
\textbf{Hongsong Wang}$^{1\dagger}$\\[2pt]
$^{1}$Southeast University
}

\iclrfinalcopy

\renewcommand{\eqref}[1]{(\ref{#1})}

\begin{document}

\maketitle

\begingroup
\renewcommand{\thefootnote}{\fnsymbol{footnote}}
\footnotetext[2]{Corresponding author.}
\endgroup

\vspace{-2.5em}
% ============================================================
% Qualitative Overview
% ============================================================
\begin{center}
    \begin{minipage}{\textwidth}
        \centering

        \includegraphics[
            width=\textwidth,
            keepaspectratio
        ]{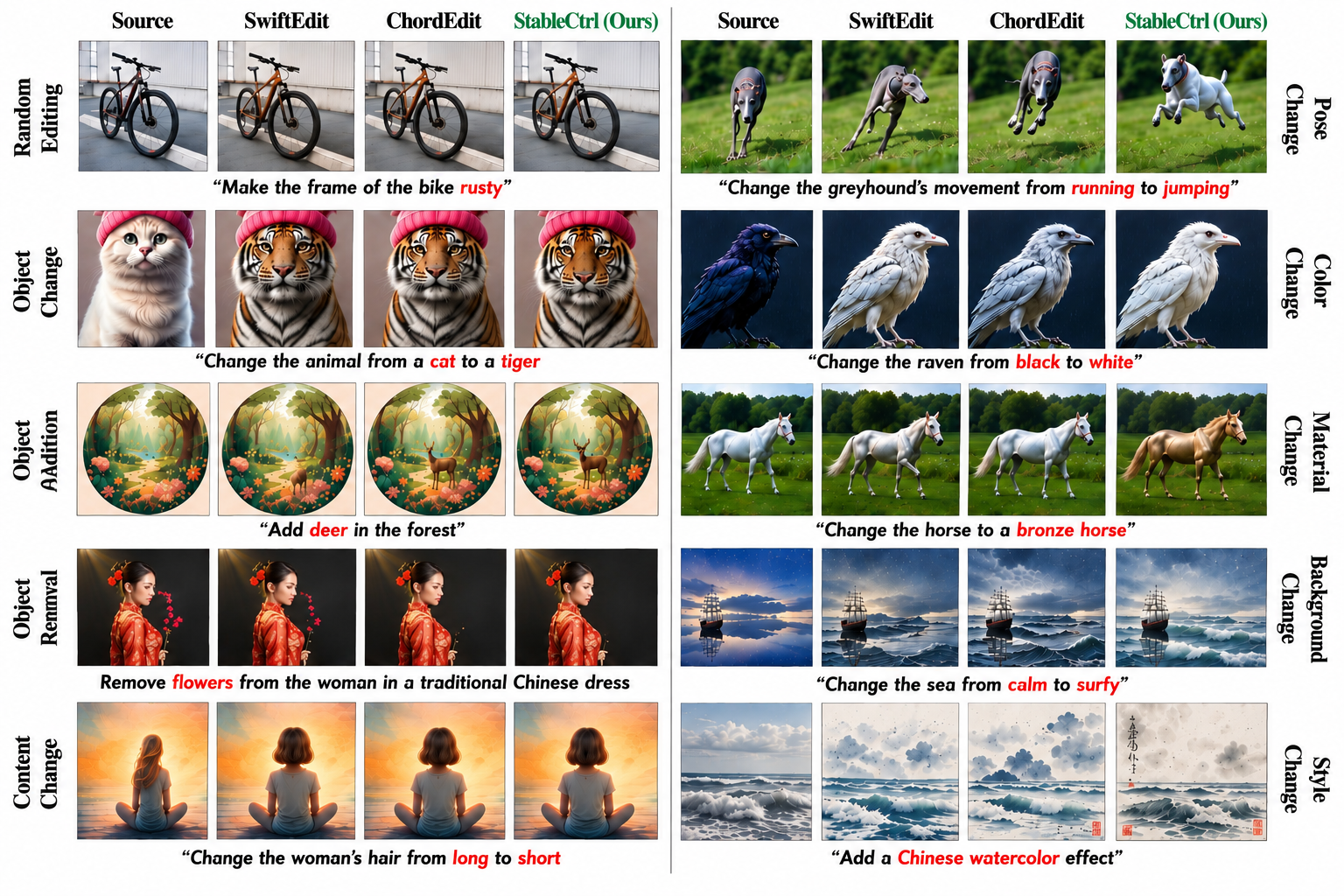}

        \vspace{-0.4em}

        \captionof{figure}{
        \textbf{Qualitative overview of StableCtrl.}
Comparison with one-step editing baselines across representative
object, attribute, background, and style edits.
StableCtrl better preserves object geometry, scene layout, and
content outside the intended editing regions across diverse scenarios.
        }
        \label{fig:qualitative_edit_types}
    \end{minipage}
\end{center}

\vspace{-0.4em}

% =========================================================
% Abstract
% =========================================================

\begin{abstract}
Recent one-step text-to-image models enable real-time image editing by completing semantic transformations in a single denoising step. However, existing training-free editors often become unstable in this setting. Source-target residuals can act as high-energy control signals, leading to structural distortion and background inconsistency. To address this issue, we introduce \textbf{StableCtrl}, a model-agnostic, training-free, and inversion-free framework for stable one-step image editing. StableCtrl casts one-step editing as a regularized optimal control problem and treats source-target residuals as noisy control cues instead of directly applying them as editing directions. This formulation yields an elliptic control equation with an explicit spectral solution. The solution admits efficient one-step optimization without iterative refinement. It regularizes the control field while retaining the dominant semantic direction. The resulting operator constrains control energy, enforces spatial smoothness, and preserves temporal reference consistency. It therefore balances semantic editing with structural preservation while suppressing unstable high-frequency perturbations through spectral low-pass filtering. StableCtrl consequently produces stable control fields that preserve scene geometry and background consistency without additional model training or latent inversion. Extensive experiments on PIE-Bench show that StableCtrl consistently improves background preservation and editing
robustness.
\href{https://github.com/ThomasWong26/StableCtrl}
{\textcolor{cvprblue}{Project Page}}.
\end{abstract}

% =========================================================
% 1. Introduction
% =========================================================

\section{Introduction}
\label{sec:introduction}

Text-guided image editing~\citep{hertz2022prompt,parmar2023zero,cao2023masactrl,huberman2024edit,li2024source,starodubcev2024invertible,xu2024inversion,miyake2025negative} aims to modify real images according to
natural language instructions while preserving content unrelated to the
requested edit.
Early diffusion-based editing methods~\citep{meng2021sdedit,avrahami2022blended,kim2022diffusionclip} perform edits through iterative
diffusion sampling,
instruction-guided generation
~\citep{brooks2023instructpix2pix,couairon2022diffedit},
typically relying on multi-step denoising or latent inversion~\citep{deutch2024turboedit,huang2025diffusion}.
Recent advances in diffusion distillation
~\citep{meng2023distillation},
consistency models~\citep{song2024improved},
rectified flow\cite{esser2024scaling}, flow matching\cite{kerrigan2023functional}, and distilled one-step backbones
~\citep{liu2023instaflow,sauer2024adversarial}
have enabled few-step and one-step image generation,
making real-time image editing possible.

Without iterative denoising, one-step editing relies on a
single latent update to perform the desired semantic
transformation~\citep{zhang2023hipa,wu2025flashedit,wu2026training}.
Raw source--target residuals can induce high-energy or spatially
unstable updates, which distort image structure and alter unedited
regions~\citep{chinchuthakun2025lusd,ren2025fds,lu2026chordedit}.
TurboEdit~\citep{deutch2024turboedit} and
InstantEdit~\citep{gong2025instantedit}
accelerate editing through efficient few-step diffusion or rectified
flow pipelines.
SwiftEdit~\citep{nguyen2025swiftedit}
enables one-step editing via dedicated inversion,
whereas FIA-Edit~\citep{yang2026fia}
improves inversion-free editing through frequency-interactive
attention.
ChordEdit~\citep{lu2026chordedit}
formulates one-step editing as a transport problem with temporally
smoothed residual fields.
Existing methods still use source--target residuals as heuristic
editing directions instead of explicitly solving for a stable control field~\citep{yan2025eedit,yi2026bridging,li2026rethinking,cui2026sam}.
As a result, harmful high-frequency perturbations remain insufficiently
controlled in one-step editing, without iterative correction during inference.

\begin{wrapfigure}{r}{0.69\columnwidth}
    \centering
    \vspace{-0.8em}
    \includegraphics[
        width=\linewidth
    ]{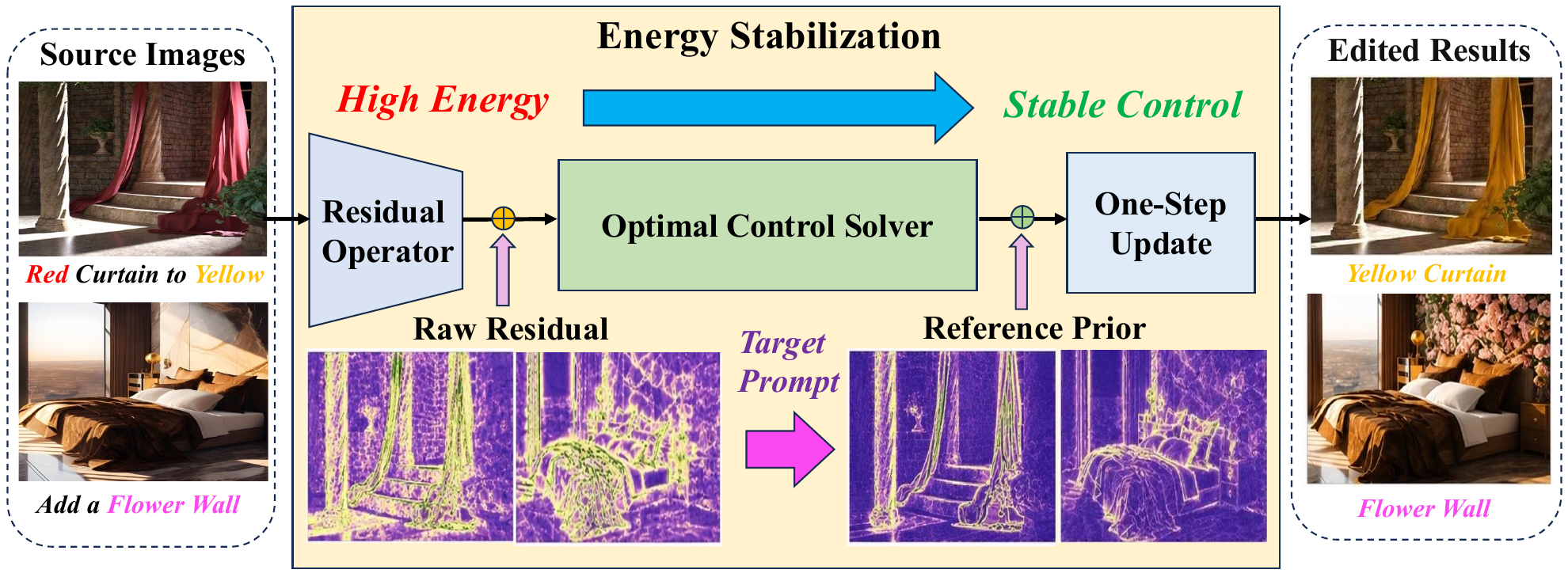}
    \vspace{-0.6em}
    \captionsetup{
        type=figure,
        font=footnotesize,
        justification=raggedright,
        singlelinecheck=false,
        skip=2pt
    }
    \caption{
    \textbf{One-step optimal control with StableCtrl.}
    StableCtrl regularizes high-energy residuals into stable control
    fields, enabling one-step editing with improved structural
    consistency and controlled semantic alignment.
}
    \label{fig:intro_teaser}
    \vspace{-0.8em}
\end{wrapfigure}

\noindent\textbf{Contribution.}
We introduce StableCtrl, a training-free and inversion-free framework
for stable one-step text-guided image editing, as illustrated in
Fig.~\ref{fig:intro_teaser}.
Rather than directly applying source--target residuals as editing
directions, StableCtrl treats them as noisy control cues and explicitly regularizes their energy, spatial smoothness, and adjacent-timestep consistency
within a unified optimal control formulation.
The resulting control operator admits a frequency-domain interpretation
as a parameterized low-pass filter that selectively suppresses high-frequency
components empirically associated with editing artifacts.
Experiments on PIE-Bench~\citep{ju2310direct} show improved preservation
of unedited regions with competitive target-prompt alignment. 

We instantiate these components as follows.
\noindent\textbf{(i) Regularized optimal control.}
We formulate one-step image editing as a regularized optimal control
problem that treats source--target residuals as noisy control cues,
enabling explicit regulation of semantic editing and latent-state
stability during one-step inference.
\textbf{(ii) Elliptic and spectral solution.}
We derive a unique elliptic control solution with energy, spatial
smoothness, and temporal reference regularization, whose spectral
representation characterizes frequency-selective suppression without
iterative optimization.
\textbf{(iii) Training-free one-step integration.}
We integrate the resulting control operator into one-step editing
without training or inversion, demonstrating improved structural
preservation and editing robustness on PIE-Bench.
% =========================================================
% 2. Related Work
% =========================================================
\section{Related Work}
\label{sec:related_work}

\noindent\textbf{Text-Guided Image Editing.}
Diffusion-based editing has been studied through noise injection and
mask estimation~\citep{meng2021sdedit,couairon2022diffedit}, attention
manipulation~\citep{hertz2022prompt}, latent inversion
~\citep{mokady2023null}, and feature reuse~\citep{tumanyan2023plug}.
Training-free methods further employ attention control
~\citep{parmar2023zero,cao2023masactrl}, semantic guidance
decomposition~\citep{jeong2026prism}, spatial regularization
~\citep{chinchuthakun2025lusd,soni2025locatedit}, and trajectory
modification~\citep{ju2310direct,xu2023inversion,kulikov2025flowedit}.
Other approaches improve reconstruction through inversion or iterative
refinement~\citep{wallace2023edict,han2024proxedit,jiao2025uniedit,
xu2026invert,zhan2026conditioning}, typically at additional inference
cost.
Among spatially regularized methods, LOCATEdit~\citep{soni2025locatedit}
optimizes cross-attention maps with a graph Laplacian, whereas our
formulation applies elliptic regularization directly to the latent
residual control field within a unified regularized optimal control formulation.

\noindent\textbf{One-Step Image Editing.}
Consistency learning, rectified flow, flow matching, and model
distillation enable efficient few-step or one-step generation
~\citep{song2020denoising,luo2023latent,liu2022flow,lipman2022flow,
liu2023instaflow,sauer2024adversarial}.
Recent editors build on these advances through few-step diffusion,
rectified-flow pipelines, frequency interaction, or inversion
~\citep{deutch2024turboedit,gong2025instantedit,alimohammadi2025cora,
yang2026fia,nguyen2025swiftedit}.
FeedEdit~\citep{fu2025feededit} regulates editing intensity through
frequency-aware feedback across denoising steps, while
ChordEdit~\citep{lu2026chordedit} constructs a low-energy,
variance-reduced field through dynamic optimal transport.
StableCtrl instead regularizes the one-step latent residual using
energy, spatial smoothness, and temporal reference terms, yielding an
elliptic equation with an explicit spectral solution.
Recent methods may also involve inversion, iterative refinement, or
multi-stage pipelines
~\citep{zhou2025multi,yang2026directedit,zhu2026gide,elezabi2026language}.
In contrast, our formulation performs explicit control regularization
within a single editing step without iterative correction,
enabling direct and efficient residual stabilization.

\section{Preliminaries}
\label{sec:preliminary}

\subsection{One-Step Image Editing}

Modern one-step text-to-image models generate an output through a
single forward transition, enabling efficient latent editing. Let
\(x_{0}\in\mathbb R^{C\times H\times W}\) denote the source latent,
and let \(c_{\mathrm{src}}\) and \(c_{\mathrm{tar}}\) denote the source
and target prompts. A one-step editor applies
\begin{equation}
x_{1}=x_{0}+u,
\label{eq:update}
\end{equation}
where \(u\in\mathbb R^{C\times H\times W}\) is the latent editing
field. For analysis, we embed this update into the controlled dynamics
\begin{equation}
\dot{x}(t)
=
v_{\theta}\bigl(x(t),t,c\bigr)+u(t),
\qquad t\in[0,1],
\label{eq:dynamics}
\end{equation}
The velocity field \(v_{\theta}\) is fixed after pre-training, while
\(u(t)\) provides the control input.
\textcolor{red!95!orange}{%
Eq.~\eqref{eq:dynamics} provides a continuous-time interpretation
of the one-step update in Eq.~\eqref{eq:update}, rather than an
additional sampling procedure.
The control \(u(t)\) represents the editing intervention along
the latent trajectory, while its time-independent approximation
yields the single latent update \(u\).
}
At the same latent state and timestep, the prompt-conditioned
velocity difference
\begin{equation}
g(x,t)
=
v_{\theta}(x,t,c_{\mathrm{tar}})
-
v_{\theta}(x,t,c_{\mathrm{src}})
\label{eq:ideal}
\end{equation}
defines the source-to-target semantic direction. We regard \(g(x,t)\)
as the ideal semantic control. During training-free inference, it is
estimated from model responses evaluated on perturbed latent samples.

\subsection{Vanilla Residual Editing}

Let \(z\sim K_{t}(\cdot\mid x_{0})\) be sampled from the forward
perturbation kernel at timestep \(t\). The observable residual is
\begin{equation}
R(x_{0},t)
=
\mathbb{E}_{z\sim K_{t}(\cdot\mid x_{0})}
\Bigl[
B_{t}\bigl(
Q(z,t,c_{\mathrm{tar}})
-
Q(z,t,c_{\mathrm{src}})
\bigr)
\Bigr],
\label{eq:obs}
\end{equation}
where \(Q(z,t,c)\) denotes the prompt-conditioned model response, and
\(B_{t}\) projects it into the latent control space. The expectation is
approximated with a finite number of noisy samples.
We decompose the residual as
\begin{equation}
R(x_{0},t)
=
g(x,t)+\epsilon_{t},
\label{eq:noise}
\end{equation}
where the residual term
\(
\epsilon_{t}=R-g
\)
collects sampling, discretization, and model approximation errors.
Since
\(\nabla R=\nabla g+\nabla\epsilon_{t}\), spatial fluctuations in the
estimation error can be transferred to the edited latent. Vanilla
residual editing sets \(u=R\) in Eq.~\eqref{eq:update}, replacing the
ideal semantic control with its observable estimate without explicitly
controlling its magnitude, spatial variation, or reference
consistency. These limitations motivate the regularized control
formulation developed in the next section.

\section{StableCtrl}
\label{sec:stablectrl}
%%%%%%%%%%%%%%%%%%%%%%%%%%%%%%%%%%%%%%%%%%%%%%%%%%%%%%%%%%%%%%%%%%%%%%%%%%

\begin{figure*}[t]
    \centering
    \includegraphics[
        width=\textwidth,
        keepaspectratio,
    ]{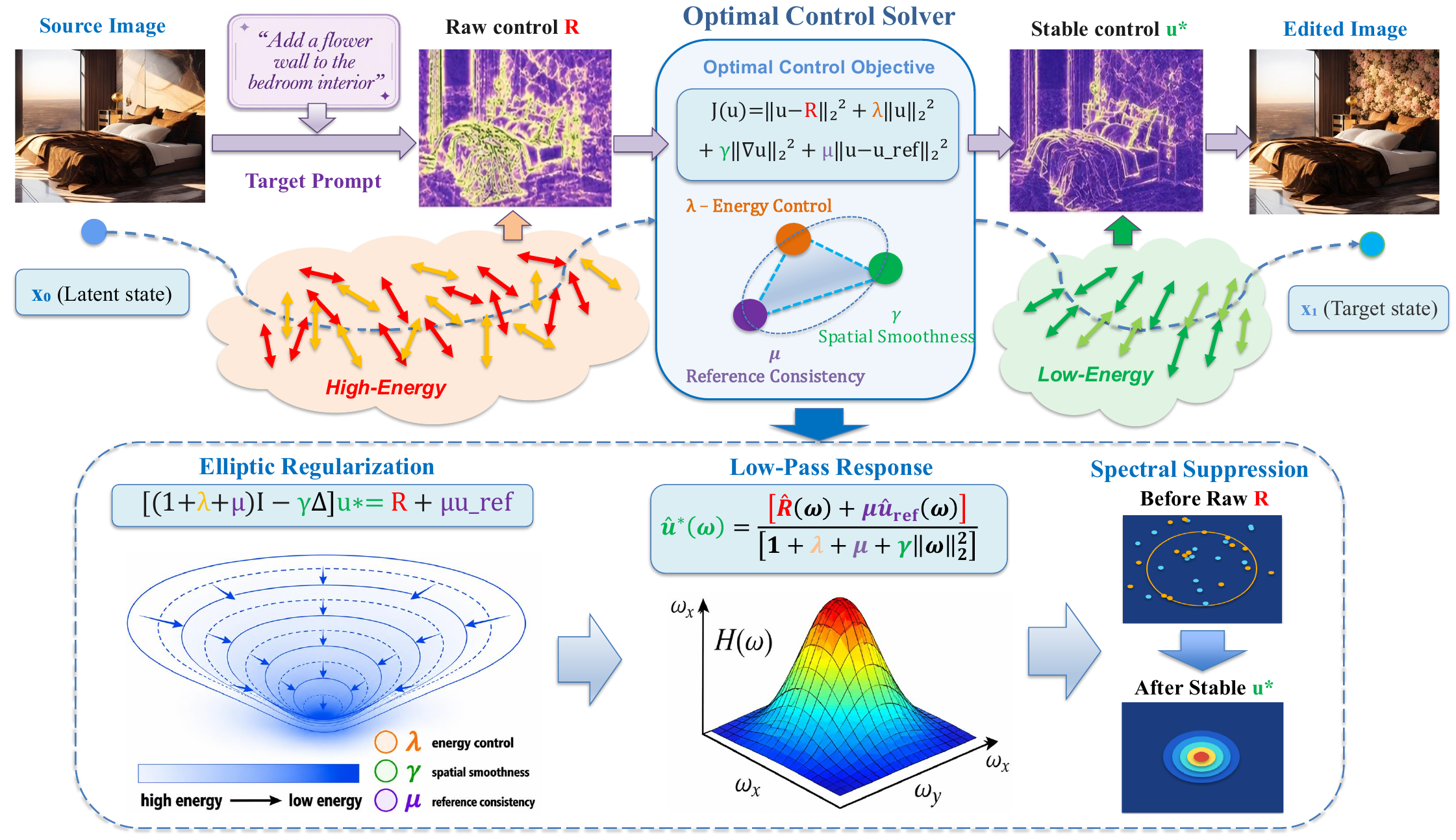}
    \caption{
    \textbf{Overview and theoretical interpretation of StableCtrl.}
    \textbf{Top:} StableCtrl converts the raw control \(R\) into a
    low-energy and spatially smooth control field \(u^{*}\).
    The optimal control solver minimizes the regularized objective and
    applies the resulting field through a single latent update.
    \textbf{Bottom:} The optimality condition gives the elliptic equation
    \(
    [(1+\lambda+\mu)I-\gamma\Delta]u^{*}
    =
    R+\mu u_{\mathrm{ref}}
    \).
    Its Fourier-domain transfer function is
    \(
    H(\omega)
    =
    (1+\lambda+\mu+\gamma\|\omega\|_2^2)^{-1}
    \).
    This response suppresses unstable high-frequency components while
    retaining the dominant editing structure.
    }
    \label{fig:stablectrl_theory}
\end{figure*}

\subsection{Optimal Control Formulation}
\label{sec:optimal_control}

As illustrated in Figure~\ref{fig:stablectrl_theory}, StableCtrl
transforms the raw semantic residual into an energy-regularized and
spatially coherent control field.
Let \(x(t)\) denote the controlled latent trajectory governed by
Eq.~\eqref{eq:dynamics}, and let \(x_{0}(t)\) denote the corresponding
trajectory without the additional control.
\textcolor{red!95!orange}{%
We consider admissible controls in
\(\mathcal U=L^{2}\!\left(0,1;H_{\mathrm{per}}^{1}
(\Omega;\mathbb R^{C})\right)\)
and formulate the continuous-time control problem through the Bolza
functional%
}
\begin{equation}
J_{\mathrm{cont}}(u)=\Phi\bigl(x(1),x_{0}(1),R\bigr)+\int_{0}^{1}\mathcal R\bigl(u(t)\bigr)\,dt,
\label{eq:oc}
\end{equation}
where the terminal cost measures the discrepancy between the
control-induced terminal displacement and the semantic displacement
specified by \(R\).
The running cost regularizes the control along the latent trajectory
and is defined as
\begin{equation}
\mathcal R\bigl(u(t)\bigr)=\lambda\|u(t)\|_{L^{2}(\Omega)}^{2}+\gamma\|\nabla u(t)\|_{L^{2}(\Omega)}^{2}+\mu\|u(t)-u_{\mathrm{ref}}(t)\|_{L^{2}(\Omega)}^{2},
\label{eq:running_cost}
\end{equation}
where \(\lambda,\gamma,\mu\geq0\).
The three terms respectively penalize control energy, spatial
variation, and deviation from the reference field
\(u_{\mathrm{ref}}\), with
\(\|\nabla u\|_{L^{2}}^{2}
=\int_{\Omega}\|\nabla u(s)\|_{F}^{2}\,ds\).
\textcolor{red!95!orange}{%
For one-step editing, we define the reference prior as
\(u_{\mathrm{ref}}=R_{t-\delta}\), where \(R_{t-\delta}\)
denotes the semantic residual evaluated at a nearby timestep
\(t-\delta\). This prior provides a temporal reference for
regularizing the optimized control field.
}
This formulation separates semantic agreement at the terminal state
from stability regularization along the control trajectory.

For one-step editing, we restrict the admissible set to
time-independent controls,
\(u(t)\equiv u\) and
\(u_{\mathrm{ref}}(t)\equiv u_{\mathrm{ref}}\)
for \(t\in[0,1]\).
Since the interval has unit length, the running cost reduces to
\(\int_{0}^{1}\mathcal R(u)\,dt=\mathcal R(u)\).
Under a local one-step approximation, the displacement induced by the
additional control satisfies
\(x(1)-x_{0}(1)\approx u\), with the update scale absorbed into the
control variable.
Because \(R\) represents the desired source-to-target semantic
displacement relative to the uncontrolled trajectory, we adopt the
quadratic terminal surrogate
\[
\Phi\bigl(x(1),x_{0}(1),R\bigr)
\approx
\|(x(1)-x_{0}(1))-R\|_{L^{2}}^{2}
\approx
\|u-R\|_{L^{2}}^{2}.
\]
Under this local approximation, substituting the surrogate cost into
Eq.~\eqref{eq:oc} yields the one-step objective
\begin{equation}
J(u)=\|u-R\|_{L^{2}(\Omega)}^{2}+\lambda\|u\|_{L^{2}(\Omega)}^{2}+\gamma\|\nabla u\|_{L^{2}(\Omega)}^{2}+\mu\|u-u_{\mathrm{ref}}\|_{L^{2}(\Omega)}^{2},
\label{eq:stablectrl_objective}
\end{equation}
where the data term preserves agreement with the semantic residual
\(R\), while the remaining terms regulate control energy, spatial
smoothness, and reference consistency.
Setting \(\lambda=\gamma=\mu=0\) recovers the direct residual solution
\(u^{*}=R\), showing that direct residual injection is a special case
of the proposed formulation.
The analysis characterizes this one-step surrogate, whose unique
elliptic optimality condition is derived in the following subsection.
%%%%%%%%%%%%%%%%%%%%%%%%%%%%%%%%%%%%%%%%%%%%%%%%%%%%%%%%%%%%%%%%%%%%%%%%%%

\subsection{Elliptic Optimality Condition}
\label{sec:elliptic_optimality}

For \(\lambda,\gamma,\mu\geq0\), the objective \(J\) in
Eq.~\eqref{eq:stablectrl_objective} is strictly convex.
\textcolor{red!95!orange}{%
For any nonzero
\(v\in H_{\mathrm{per}}^{1}(\Omega;\mathbb R^{C})\), its second variation satisfies
\(2(1+\lambda+\mu)\|v\|_{L^{2}}^{2}
+2\gamma\|\nabla v\|_{L^{2}}^{2}>0\),
which ensures uniqueness whenever a minimizer exists.%
}
Differentiating \(J(u^{*}+\varepsilon v)\) with respect to
\(\varepsilon\) at \(\varepsilon=0\) yields the weak optimality condition
\begin{equation}
0=\langle u^{*}-R,v\rangle+\lambda\langle u^{*},v\rangle+\gamma\langle\nabla u^{*},\nabla v\rangle+\mu\langle u^{*}-u_{\mathrm{ref}},v\rangle,\qquad
\forall v\in \textcolor{red!95!orange}{H_{\mathrm{per}}^{1}}(\Omega;\mathbb R^{C}),
\label{eq:stationary}
\end{equation}
where all inner products are taken over \(L^{2}(\Omega)\).

\textcolor{red!95!orange}{%
Under periodic boundary conditions, integration by parts gives
\(\langle\nabla u^{*},\nabla v\rangle
=-\langle\Delta u^{*},v\rangle\).
Substituting this relation into Eq.~\eqref{eq:stationary} and using the
arbitrariness of \(v\) yields the elliptic optimality equation}
\begin{equation}
\bigl[(1+\lambda+\mu)I-\gamma\Delta\bigr]u^{*}=R+\mu u_{\mathrm{ref}},
\label{eq:euler}
\end{equation}
\textcolor{red!95!orange}{%
where the positive zeroth-order coefficient ensures invertibility
despite the constant-function null space of the periodic Laplacian.}

Let
\(\mathcal L=(1+\lambda+\mu)I-\gamma\Delta\).
For \(\gamma>0\), the associated bilinear form
\(a(u,v)=(1+\lambda+\mu)\langle u,v\rangle
+\gamma\langle\nabla u,\nabla v\rangle\)
is continuous and coercive on \(H^{1}(\Omega;\mathbb R^{C})\), with
\(a(u,u)\geq
\min\{1+\lambda+\mu,\gamma\}\|u\|_{H^{1}}^{2}\).
The Lax--Milgram theorem therefore guarantees the existence and
uniqueness of a weak solution to Eq.~\eqref{eq:euler}.
For \(\gamma=0\), the operator reduces to multiplication by the
positive scalar \(1+\lambda+\mu\), and the solution remains unique.
Thus, in both cases, the optimal control can be represented as
\begin{equation}
u^{*}=\mathcal L^{-1}\bigl(R+\mu u_{\mathrm{ref}}\bigr),
\label{eq:solution}
\end{equation}
where \(\mathcal L^{-1}\) denotes the corresponding solution operator
rather than an explicitly formed matrix inverse.
This operator maps the semantic residual and reference prior to a
unique, energy-regularized, and spatially coherent control field.

\begin{table*}[t]
\centering
\scriptsize
\setlength{\tabcolsep}{2pt}
\renewcommand{\arraystretch}{1.08}

\caption{
\textbf{Quantitative comparison on PIE-Bench under the no-cleanup protocol.}
We compare multi-step, few-step, and one-step editing methods in terms of
structural consistency, semantic alignment, and inference efficiency.
T/I-free denotes training-free/inversion-free.
Best results are shown in \textbf{bold}, and second-best results are
\underline{underlined}.
}
\label{tab:main_piebench}

\begin{tabular}{@{}llccc|cc|c|cccc@{}}
\toprule

\textbf{Type}
& \textbf{Method}
& \multicolumn{3}{c|}{\textbf{Structure}}
& \multicolumn{2}{c|}{\textbf{CLIP}}
& \textbf{Property}
& \multicolumn{4}{c}{\textbf{Efficiency}}
\\

\cmidrule(lr){3-5}
\cmidrule(lr){6-7}
\cmidrule(lr){8-8}
\cmidrule(l){9-12}

&
& \textbf{PSNR}$\uparrow$
& \makecell{\textbf{MSE}\\$\times10^{3}\downarrow$}
& \makecell{\textbf{LPIPS}\\$\times10^{3}\downarrow$}
& \textbf{Whole}$\uparrow$
& \textbf{Edit.}$\uparrow$
& \textbf{T/I-free}
& \textbf{Step}
& \textbf{NFE}
& \makecell{\textbf{Time}\\(s)$\downarrow$}
& \makecell{\textbf{VRAM}\\(MiB)$\downarrow$}
\\

\midrule

% ==================== Multi-step ====================

\multirow{7}{*}{\makecell[c]{Multi-step\\$\geq30$}}

& DDIM + MasaCtrl~\citep{cao2023masactrl}
& 21.25 & 8.58 & 106.59
& 24.13 & 21.13
& \yes/\no
& 50 & 100 & 55.20 & 12272
\\

& Direct Inv. + MasaCtrl~\citep{cao2023masactrl}
& 21.78 & 7.99 & 87.38
& 24.42 & 21.38
& \yes/\no
& 50 & 100 & 79.10 & 12272
\\

& DDIM + PnP~\citep{tumanyan2023plug}
& 21.26 & 8.42 & 113.58
& 25.45 & 22.54
& \yes/\no
& 50 & 100 & 28.01 & 9262
\\

& Direct Inv. + PnP~\citep{tumanyan2023plug}
& 21.43 & 8.10 & 106.26
& \underline{25.48} & 22.63
& \yes/\no
& 50 & 100 & 28.03 & 9262
\\

& SDEdit~\citep{meng2021sdedit}
& 20.91 & 10.82 & 121.35
& 23.88 & 20.94
& \yes/\no
& 50 & 100 & 28.50 & 10240
\\

& Prompt-to-Prompt~\citep{hertz2022prompt}
& 21.67 & 9.34 & 110.28
& 24.92 & 21.71
& \yes/\no
& 50 & 100 & 26.10 & 11050
\\

& FlowEdit~\citep{kulikov2025flowedit}
& 22.17 & 7.69 & 104.81
& \textbf{26.64} & \textbf{23.69}
& \yes/\yes
& 33 & 33 & 7.22 & 17140
\\

\midrule

% ==================== Few-step ====================

\multirow{3}{*}{\makecell[c]{Few-step\\$4$}}

& TurboEdit~\citep{deutch2024turboedit}
& 21.44 & 9.49 & 108.60
& 24.66 & 21.79
& \yes/\yes
& 4 & 4 & 2.69 & 13826
\\

& InfEdit~\citep{xu2023inversion}
& \underline{24.14} & 6.82 & \underline{55.69}
& 24.89 & 21.88
& \yes/\yes
& 4 & 4 & 1.41 & \underline{6502}
\\

& InstantEdit~\citep{gong2025instantedit}
& 23.80 & \underline{4.21} & 60.92
& 24.97 & 21.82
& \yes/\no
& 4 & 8 & 1.30 & 16270
\\

\midrule

% ==================== One-step ====================

\multirow{4}{*}{One-step}

& SwiftEdit~\citep{nguyen2025swiftedit}
& 21.71 & 8.22 & 91.22
& 24.93 & 21.85
& \no/\no
& 1 & 2 & 0.54 & 15060
\\

& ChordEdit~\citep{lu2026chordedit}
& \textcolor{red!95!orange}{22.20} & 7.13
& \textcolor{red!95!orange}{128.25}
& 25.12 & \textcolor{red!95!orange}{\underline{22.96}}
& \yes/\yes
& 1 & 2
& \textcolor{red!95!orange}{\underline{0.27}}
& \textcolor{red!95!orange}{\underline{5916}}
\\

& ChordEdit (w/o prox.)~\citep{lu2026chordedit}
& \textcolor{red!95!orange}{23.89} & 6.56
& \textcolor{red!95!orange}{88.36}
& 24.11 & \textcolor{red!95!orange}{21.87}
& \yes/\yes
& 1 & 1
& \textcolor{red!95!orange}{\textbf{0.23}}
& \textcolor{red!95!orange}{\underline{5916}}
\\

\rowcolor{gray!12}
& \textbf{StableCtrl}
& \textbf{27.46} & \textbf{2.86} & \textbf{55.55}
& 23.34 & 21.26
& \yes/\yes
& 1 & 1
& \textcolor{red!95!orange}{\textbf{0.23}}
& \textcolor{red!95!orange}{\textbf{5914}}
\\

\bottomrule
\end{tabular}

\end{table*}

\begin{figure*}[t]
    \centering
    \includegraphics[
        width=\textwidth,
        keepaspectratio
    ]{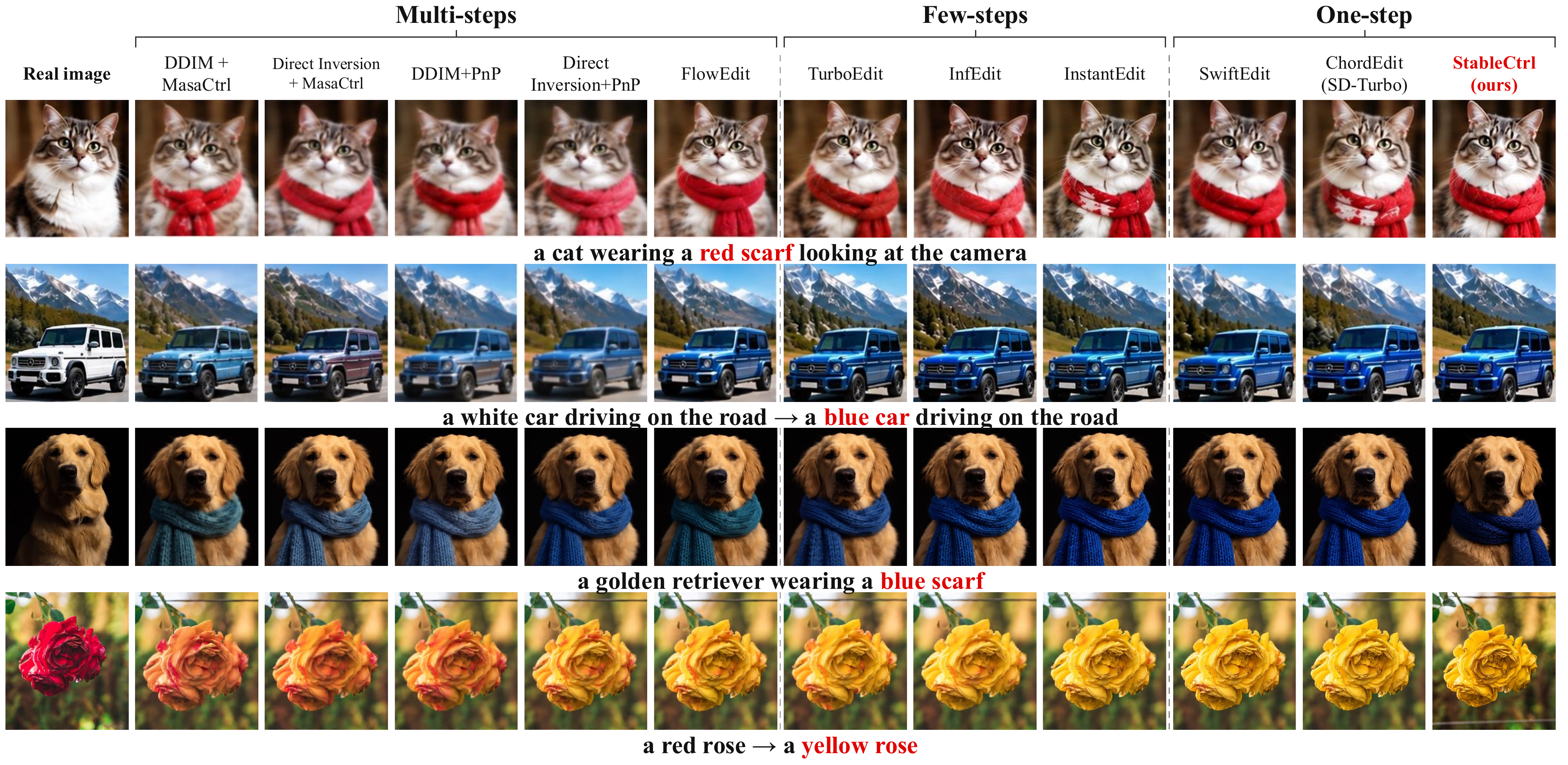}
    \vspace{-0.5em}
    \caption{
   \textbf{Qualitative comparison across inference regimes.}
We compare representative multi-step, few-step, and one-step methods
for real-image editing.
StableCtrl achieves the intended edits while better preserving
object structure and scene content in a single step.
    }
    \label{fig:qualitative_overview}
    \vspace{-0.7em}
\end{figure*}

\subsection{Spectral Filtering}
\label{sec:spectral_filtering}

Figure~\ref{fig:stablectrl_theory} illustrates the spectral
interpretation of Eq.~\eqref{eq:solution}.
\textcolor{red!95!orange}{%
Under periodic boundary conditions, we use a Fourier spectral
discretization of Eq.~\eqref{eq:euler}, with
\(\mathcal{F}[\Delta u](\omega)
=-\|\omega\|_{2}^{2}\hat{u}(\omega)\).\textcolor{red!95!orange}{%
For an \(H\times W\) latent grid, the frequencies are
\(\omega_k=2\pi\,\mathrm{fftfreq}(H)_k\) and
\(\omega_l=2\pi\,\mathrm{fftfreq}(W)_l\).}
This yields an algebraic relation at each frequency.}
Since
\(1+\lambda+\mu+\gamma\|\omega\|_{2}^{2}>0\)
for \(\lambda,\gamma,\mu\geq0\), the solution is uniquely determined as
\begin{equation}
\hat{u}^{*}(\omega)=\frac{\hat{R}(\omega)+\mu\hat{u}_{\mathrm{ref}}(\omega)}{1+\lambda+\mu+\gamma\|\omega\|_{2}^{2}},
\label{eq:spectral}
\end{equation}
where the corresponding spectral gain is
\(H(\omega)
=(1+\lambda+\mu+\gamma\|\omega\|_{2}^{2})^{-1}\).
Because \(H\) depends only on \(r=\|\omega\|_{2}\), the induced
filtering is isotropic.
For \(\gamma>0\),
\(\partial H/\partial r^{2}=-\gamma H^{2}<0\),
showing that the gain decreases monotonically with spatial frequency.
StableCtrl therefore progressively attenuates rapidly varying
residual components while retaining dominant low-frequency structures.

The spectral representation further provides an \(L^2\)-control stability bound.
Using Parseval's identity together with
\(H(\omega)\leq(1+\lambda+\mu)^{-1}\), we obtain
\begin{equation}
\|u^{*}\|_{L^{2}}\leq\frac{\|R\|_{L^{2}}+\mu\|u_{\mathrm{ref}}\|_{L^{2}}}{1+\lambda+\mu},
\label{eq:stability_bound}
\end{equation}
which shows that the optimized control field cannot arbitrarily
amplify the input residual energy.
The parameter \(\lambda\) uniformly reduces the spectral gain, while
\(\gamma\) controls its frequency-dependent decay.
The parameter \(\mu\) incorporates the reference prior
while simultaneously increasing attenuation through the denominator.
Together, these complementary effects yield a bounded and spatially coherent control
field with frequency-selective suppression of unstable components.

\section{Experiments}

\subsection{Experimental Setup}
\noindent\textbf{Dataset and Evaluation Metrics.}
Experiments are conducted on
PIE-Bench~\citep{ju2310direct}, a standard benchmark for text-guided
image editing.
The benchmark contains 700 editing pairs spanning ten edit categories,
including object, attribute, color, style, and background editing.
Each sample provides a source image, source and target prompts, and a
ground-truth editing mask.
We follow the official evaluation protocol.
Editing fidelity is evaluated using PSNR,
LPIPS~\citep{zhang2018unreasonable}, and structure distance.
Semantic alignment with the target prompt is measured by
CLIP-Edited~\citep{radford2021learning}.
We also report the average inference time and GPU memory.

% ============================================================
% Hyperparameter Sensitivity
% ============================================================
\begin{figure}[t]
    \centering

    \includegraphics[
        width=\columnwidth,
        keepaspectratio
    ]{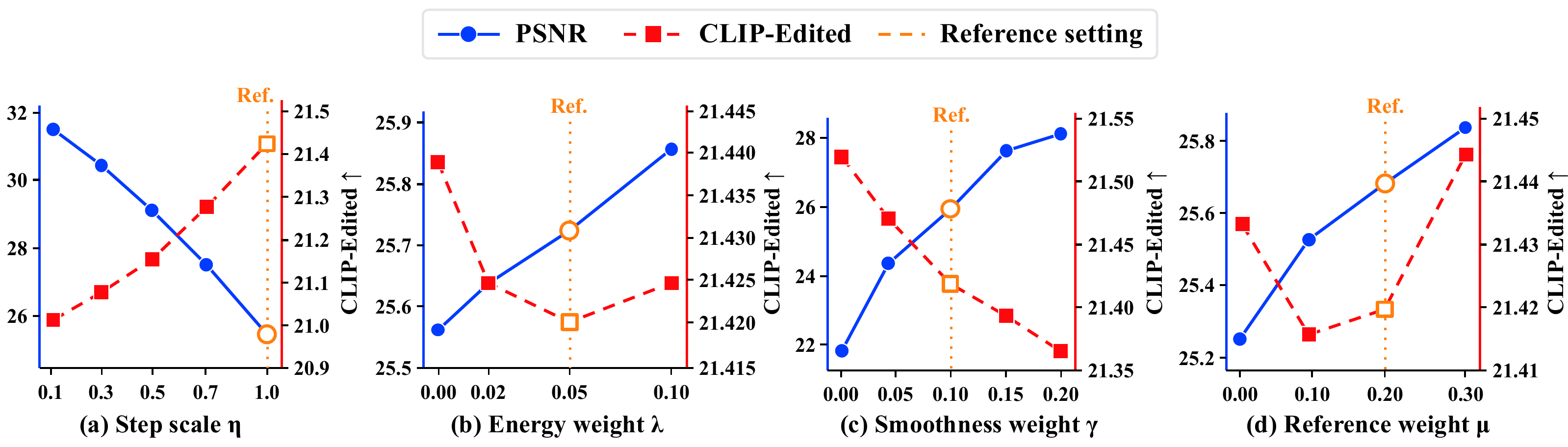}

    \vspace{-0.4em}

    \caption{
    \textbf{Controlled-variable analysis of StableCtrl.}
    Each panel varies one hyperparameter while fixing the others.
    Blue solid and red dashed curves show PSNR and CLIP-Edited, respectively.
    Orange markers denote the selected setting within this
controlled-variable study.
    }
    \label{fig:controlled_variable_trends}

    \vspace{-0.7em}
\end{figure}

% ============================================================
% Frequency and Energy Analysis
% ============================================================
\begin{figure}[t]
    \centering

    \includegraphics[
        width=\columnwidth,
        keepaspectratio
    ]{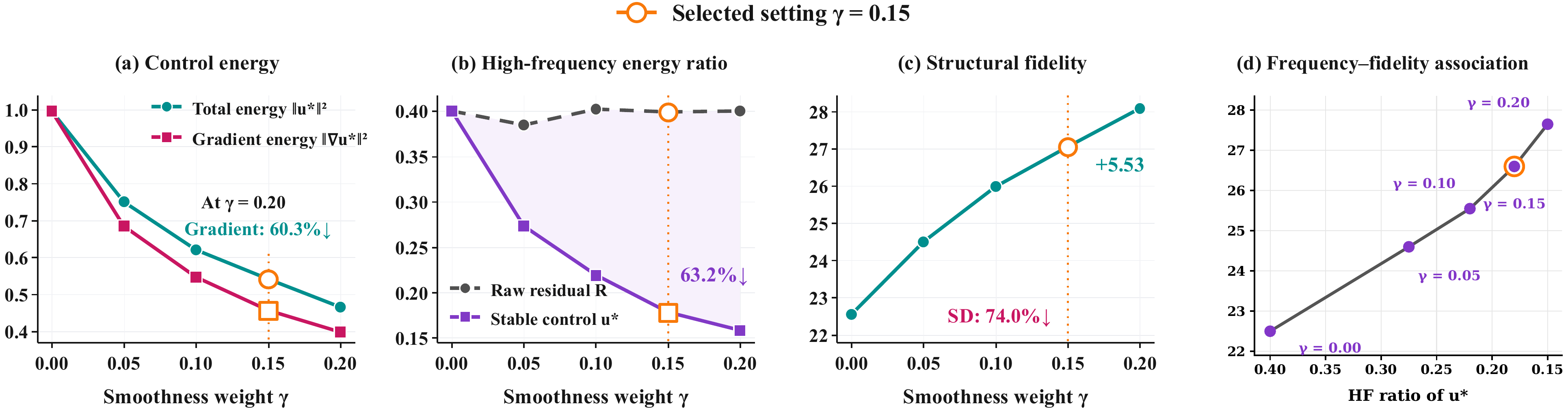}

    \vspace{-0.4em}

    \caption{
\textbf{Frequency and energy analysis of StableCtrl.}
Panels (a)--(d) analyze the effects of \(\gamma\) on control energy,
frequency characteristics, and structural fidelity.
Orange markers denote the adopted setting \((\gamma=0.15)\).
This trend is consistent with the spectral filtering interpretation.
}
    \label{fig:frequency_energy_analysis}

    \vspace{-0.7em}
\end{figure}

\noindent\textbf{Implementation Details.}
All experiments use pretrained SD-Turbo~\citep{sauer2024adversarial}
without additional training or fine-tuning.
Following ChordEdit~\citep{lu2026chordedit}, we use shared-noise Monte
Carlo estimation with \(n=1\) by default.
Unless otherwise specified, the default configuration used for
evaluation is
\(\lambda=0.08\), \(\gamma=0.15\), \(\mu=0.25\),
\(\eta=0.9\), and \(\delta=0.15\), with
\(u_{\mathrm{ref}}=R_{t-\delta}\).
\textcolor{red!95!orange}{%
Residuals are evaluated at \(t_s=0.90\) and
\(t_{\mathrm{ref}}=0.75\).%
}
For the controlled-variable study in
Fig.~\ref{fig:controlled_variable_trends},
\textcolor{red!95!orange}{%
we vary one parameter at a time around
\((\eta,\lambda,\gamma,\mu)=(1.0,0.05,0.10,0.20)\).
The objective-term ablations use this earlier configuration
with cleanup, whereas the full method uses the final settings
without cleanup.
The reference-prior ablation reports mean $\pm$ standard
deviation over seeds 42, 43, and 44 under the final settings.%
}
\textcolor{red!95!orange}{%
With \(n=1\), four condition--time branches are evaluated
in one batched UNet call (NFE=1).%
}
\textcolor{red!95!orange}{%
Unless otherwise specified, evaluations use identical metrics,
random seeds, and PIE-Bench masks without cleanup.%
}
Experiments use PyTorch on a single NVIDIA RTX~4090 GPU.

\subsection{Results and Analysis}
\label{sec:results}

\noindent\textbf{Comparison with State-of-the-Art Methods.}
Table~\ref{tab:main_piebench} compares multi-step, few-step, and
one-step editors on PIE-Bench under the no-cleanup protocol.
Among one-step methods, our method achieves the highest structural
fidelity, with a lower CLIP-E score reflecting the trade-off between
structural preservation and semantic alignment.
\textcolor{red!95!orange}{%
Using the same SD-Turbo backbone, it improves over ChordEdit (w/o prox.)
from \(23.89\) to \(27.46\) in PSNR
and reduces LPIPS from
\(88.36\times10^{-3}\) to \(55.55\times10^{-3}\).%
}
\textcolor{red!95!orange}{%
Both methods achieve comparable runtime (0.23 s per image),
with peak VRAM usage of 5916 MiB and 5914 MiB, respectively.%
}
The full ChordEdit configuration is also included for comparison.
\textcolor{red!95!orange}{%
Inference uses one batched UNet call with four condition--time
branches, followed by an elliptic solve and a single latent
update, without inversion or iterative optimization.%
}
Figure~\ref{fig:qualitative_edit_types} compares the one-step results
with SwiftEdit~\citep{nguyen2025swiftedit} and
ChordEdit~\citep{lu2026chordedit}.
Across different edit types, the results show better preservation of
object boundaries, scene layout, and unedited regions while retaining
the intended semantic changes across a range of editing scenarios.

\noindent\textbf{Hyperparameter Sensitivity.}
Figure~\ref{fig:controlled_variable_trends} independently varies each
hyperparameter around the reference configuration
\(\eta=1.0\), \(\lambda=0.05\), \(\gamma=0.10\), and \(\mu=0.20\).
Increasing \(\eta\) strengthens semantic editing but gradually reduces
structural fidelity, whereas increasing \(\lambda\) slightly improves
PSNR with little change in CLIP-E.
The smoothness weight \(\gamma\) produces the largest fidelity gain,
highlighting the importance of spatial regularization.
Increasing \(\mu\) improves structural preservation with only
minor changes in semantic alignment.
Overall, the selected configuration, marked in orange, provides a
favorable balance between structural fidelity and semantic alignment
across the evaluated settings.

\begin{figure*}[t]
    \centering
    \includegraphics[
        width=0.98\textwidth,
        keepaspectratio
    ]{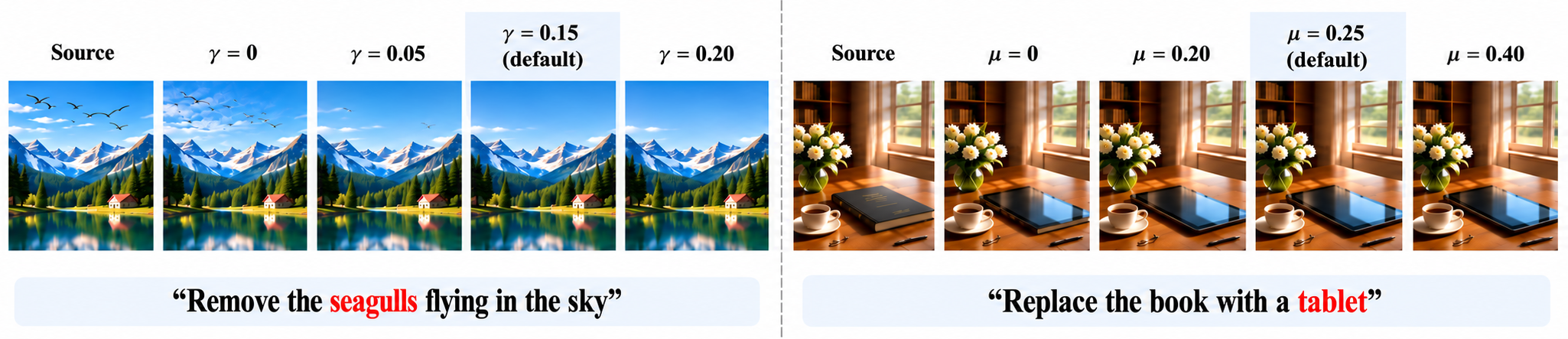}

    \vspace{-0.5em}

    \caption{
    \textbf{Qualitative analysis of key regularization weights.}
    We visualize the effects of the smoothness weight \(\gamma\) and
    reference weight \(\mu\) across representative editing tasks.
    The adopted settings provide a favorable balance between effective
    semantic editing and structural preservation.
    }
    \label{fig:qualitative_regularization}

    \vspace{-0.7em}
\end{figure*}

% ============================================================
% Ablation Tables
% ============================================================
\begin{table*}[t]
    \centering

    % --------------------------------------------------------
    % Left: Objective-Term Ablation
    % --------------------------------------------------------
    \begin{minipage}[t]{0.46\textwidth}
        \centering

        \caption{
\textbf{Component ablation of StableCtrl.}
\textcolor{red!95!orange}{
Bold values indicate the best results.
}
}
        \label{tab:structure_semantic_tradeoff}

        \vspace{2pt}
        \scriptsize
        \setlength{\tabcolsep}{2.8pt}
        \renewcommand{\arraystretch}{1.00}

        \resizebox{\linewidth}{!}{
        \begin{tabular}{@{}lcccc@{}}
        \toprule
        \textbf{Setting}
        & \multicolumn{3}{c}{\textbf{Structural Preservation}}
        & \multicolumn{1}{c}{\textbf{Semantic}} \\
        \cmidrule(lr){2-4}
        \cmidrule(lr){5-5}

        & \textbf{PSNR}$\uparrow$
        & \textbf{LPIPS}$\times10^{3}\downarrow$
        & \textbf{SD}$\times10^{3}\downarrow$
        & \textbf{CLIP-E}$\uparrow$ \\
        \midrule

        w/o \(\gamma\)-term
        & 21.50
        & 122.00
        & 16.80
        & \(\mathbf{21.94}\) \\

        w/o \(\lambda\)-term
        & 25.54
        & 76.00
        & 7.00
        & 21.44 \\

        w/o \(\mu\)-term
        & 25.23
        & 81.00
        & 7.90
        & 21.44 \\

w/o Reference Prior
& 25.70
& 74.00
& \(\mathbf{6.60}\)
& 21.42 \\

        \midrule
        \rowcolor{gray!12}
        \textbf{StableCtrl}
        & \(\mathbf{27.46}\)
        & \(\mathbf{56.00}\)
        & 7.40
        & 21.26 \\

        \bottomrule
        \end{tabular}
        }

    \end{minipage}
    \hfill
    % --------------------------------------------------------
    % Right: Reference-Prior Ablation
    % --------------------------------------------------------
    \begin{minipage}[t]{0.51\textwidth}
        \centering

       \caption{
\textbf{Ablation of reference-prior design.}
\textcolor{red!95!orange}{
Results are reported as mean $\pm$ standard deviation
over three random seeds.
}
}
        \label{tab:reference_ablation}

        \vspace{2pt}
        \scriptsize
        \setlength{\tabcolsep}{2.8pt}
        \renewcommand{\arraystretch}{1.00}

        \resizebox{\linewidth}{!}{
        \begin{tabular}{@{}lcccc@{}}
        \toprule
        \textbf{Reference}
        & \textbf{PSNR}$\uparrow$
        & \textbf{LPIPS}$\times10^{3}\downarrow$
        & \textbf{CLIP-E}$\uparrow$
        & \textbf{Time (s)}$\downarrow$ \\
        \midrule

        Reference-free
        & \(\mathbf{27.50 \pm 0.15}\)
        & \(\mathbf{56.04 \pm 2.15}\)
        & \(21.22 \pm 0.02\)
        & \(0.233 \pm 0.002\) \\

        Current \(R_t\)
        & \(26.24 \pm 0.19\)
        & \(70.28 \pm 2.94\)
        & \(\mathbf{21.32 \pm 0.02}\)
        & \(\mathbf{0.231 \pm 0.000}\) \\

        Future \(R_{t+\delta}\)
        & \(26.85 \pm 0.18\)
        & \(61.85 \pm 2.50\)
        & \(21.29 \pm 0.02\)
        & \(0.288 \pm 0.001\) \\

        Bidirectional
        & \(27.13 \pm 0.17\)
        & \(59.17 \pm 2.31\)
        & \(21.27 \pm 0.02\)
        & \(0.289 \pm 0.000\) \\

        Random
        & \(26.88 \pm 0.12\)
        & \(61.47 \pm 0.09\)
        & \(21.24 \pm 0.01\)
        & \(0.232 \pm 0.001\) \\

        \midrule
        \rowcolor{gray!12}
        \textbf{Previous \(R_{t-\delta}\)}
        & \(27.29 \pm 0.15\)
        & \(57.91 \pm 2.16\)
        & \(21.27 \pm 0.02\)
        & \(0.232 \pm 0.001\) \\

        \bottomrule
        \end{tabular}
        }

    \end{minipage}

    \vspace{-0.5em}
\end{table*}

% ============================================================
% Temporal Interval + Monte Carlo Sample Count
% ============================================================
\begin{table*}[t]
    \centering

    % --------------------------------------------------------
    % Left: Temporal Reference Interval
    % --------------------------------------------------------
    \begin{minipage}[t]{0.49\textwidth}
        \centering

        \caption{
        \textbf{Effect of the reference interval \(\delta\).}
\(\dagger\) denotes the default setting used throughout the main experiments;
bold indicates the best result.
        }
        \label{tab:delta_ablation}

        \vspace{2pt}
        \scriptsize
        \setlength{\tabcolsep}{2.8pt}
        \renewcommand{\arraystretch}{1.00}

        \resizebox{\linewidth}{!}{
        \begin{tabular}{@{}ccccc@{}}
        \toprule
        \textbf{\(\delta\)}
        & \textbf{PSNR}$\uparrow$
        & \textbf{LPIPS}$\times10^3\downarrow$
        & \textbf{SD}$\times10^3\downarrow$
        & \textbf{CLIP-E}$\uparrow$ \\
        \midrule

        0.05
        & $26.87 \pm 0.17$
        & $62.04 \pm 2.49$
        & $8.45 \pm 0.56$
        & $\mathbf{21.32 \pm 0.02}$ \\

        0.10
        & $27.15 \pm 0.16$
        & $59.22 \pm 2.24$
        & $8.30 \pm 0.41$
        & $21.29 \pm 0.02$ \\

        \rowcolor{gray!12}
        $0.15^{\dagger}$
        & $27.29 \pm 0.15$
        & $57.91 \pm 2.16$
        & $7.89 \pm 0.46$
        & $21.27 \pm 0.02$ \\

        0.20
        & $27.36 \pm 0.15$
        & $57.29 \pm 2.13$
        & $7.68 \pm 0.43$
        & $21.24 \pm 0.03$ \\

        0.30
        & $\mathbf{27.45 \pm 0.15}$
        & $\mathbf{56.55 \pm 2.14}$
        & $\mathbf{7.46 \pm 0.44}$
        & $21.24 \pm 0.02$ \\

        \bottomrule
        \end{tabular}
        }

    \end{minipage}
    \hfill
    % --------------------------------------------------------
    % Right: Monte Carlo Sample Count
    % --------------------------------------------------------
    \begin{minipage}[t]{0.49\textwidth}
        \centering

        \caption{
        \textbf{Effect of the Monte Carlo sample count.}
        \(\dagger/\ddagger\) denote the default/recommended settings;
        bold indicates the best result.
        }
        \label{tab:mc_ablation}

        \vspace{2pt}
        \scriptsize
        \setlength{\tabcolsep}{2.8pt}
        \renewcommand{\arraystretch}{1.00}

        \resizebox{\linewidth}{!}{
        \begin{tabular}{@{}ccccc@{}}
        \toprule
        \textbf{\(n\)}
        & \textbf{PSNR}$\uparrow$
        & \textbf{LPIPS}$\times10^3\downarrow$
        & \textbf{CLIP-E}$\uparrow$
        & \textbf{Time (s)}$\downarrow$ \\
        \midrule

        \rowcolor{gray!12}
        $1^{\dagger}$
        & $27.29 \pm 0.15$
        & $57.91 \pm 2.16$
        & $\mathbf{21.27 \pm 0.02}$
        & $\mathbf{0.233 \pm 0.003}$ \\

        2
        & $28.62 \pm 0.04$
        & $43.98 \pm 0.29$
        & $21.15 \pm 0.01$
        & $0.325 \pm 0.001$ \\

        $4^{\ddagger}$
        & $29.52 \pm 0.01$
        & $36.50 \pm 0.14$
        & $21.10 \pm 0.02$
        & $0.522 \pm 0.001$ \\

        8
        & $\mathbf{30.14 \pm 0.03}$
        & $\mathbf{33.00 \pm 0.03}$
        & $21.07 \pm 0.01$
        & $0.912 \pm 0.001$ \\

        \bottomrule
        \end{tabular}
        }

    \end{minipage}

    \vspace{-0.4em}
\end{table*}

\begin{figure}[t]
    \centering
    \includegraphics[
        width=\linewidth
    ]{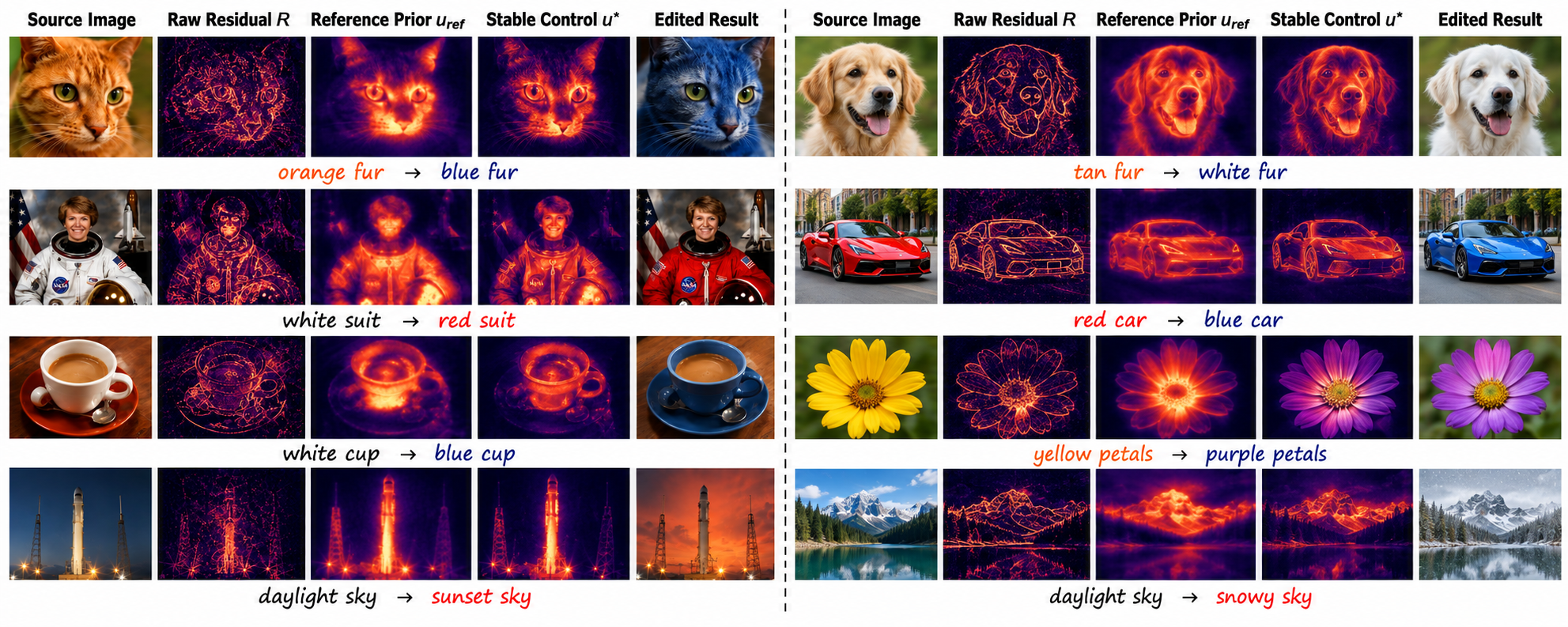}

    \vspace{-0.4em}

    \caption{
    \textbf{Visualization of the StableCtrl inference process.}
    From left to right, we show the source image, raw control field
    \(R\), reference prior \(u_{\mathrm{ref}}\), optimized control
    \(u^{*}\), and edited result.
    The reference prior retains the dominant spatial structure, while
    the elliptic solver suppresses scattered high-frequency responses
    to produce a smoother, spatially coherent control field.
}
    \label{fig:stable_control_visualization}

    \vspace{-0.7em}
\end{figure}

\noindent\textbf{Frequency and Energy Analysis.}
Figure~\ref{fig:frequency_energy_analysis} studies the effect of the
smoothness weight \(\gamma\), with
\(\lambda=0.08\), \(\mu=0.25\), and \(\eta=0.9\).
As \(\gamma\) increases, both the total energy
\(\|u^*\|_2^2\) and gradient energy
\(\|\nabla u^*\|_2^2\) decrease, together with the high-frequency
ratio of the optimized control field.
In contrast, the high-frequency ratio of the raw residual \(R\)
remains nearly unchanged because regularization is applied only when
solving for \(u^*\).
Panels (c) and (d) further show that reduced high-frequency energy is
associated with higher PSNR and lower structural deviation.
These results support the spectral filtering interpretation in
Section~\ref{sec:spectral_filtering}.
We select \(\gamma=0.15\), marked in orange, based on the
structure--semantic trade-off in the controlled-variable analysis.

% ============================================================
% Ablation of Objective Terms
% ============================================================
\noindent\textbf{Ablation of Objective Terms.}
Table~\ref{tab:structure_semantic_tradeoff} evaluates the contribution
of individual components in the StableCtrl objective.
Specifically, w/o \(\gamma\) sets \(\gamma=0\), w/o \(\lambda\)
sets \(\lambda=0\), and w/o \(\mu\)-term sets \(\mu=0\), thereby
removing the corresponding regularization term.
\textcolor{red!95!orange}{
Removing the temporal reference sets \(u_{\mathrm{ref}}=0\)
while retaining \(\mu>0\), yielding an additional energy penalty.
}
\textcolor{red!95!orange}{
The component-removal variants use an earlier configuration,
as detailed in the implementation settings.
}
\textcolor{red!95!orange}{
The variant without spatial regularization shows the
largest reduction in structural fidelity.
}
The energy and reference components provide complementary constraints
on the control field, with individual removals yielding different
trade-offs across structural metrics.
\textcolor{red!95!orange}{
The full method achieves the highest PSNR and lowest LPIPS
among the reported settings, although the comparisons
are not fully controlled.
}

\par
\vspace{3pt}

\noindent\textbf{Reference-Prior Design.}
Table~\ref{tab:reference_ablation} studies how different
reference constructions affect the structure--semantic trade-off.
We consider reference-free, current, future, bidirectional,
random, and previous-residual references.
\textcolor{red!95!orange}{
Reference-free sets \(u_{\mathrm{ref}}=0\) while
retaining \(\mu=0.25\).
Although reference-free achieves slightly better PSNR and
LPIPS, the previous-residual reference yields higher CLIP-E,
indicating a preservation--alignment trade-off.
}
The previous residual \(R_{t-\delta}\) is therefore adopted
to balance structural preservation and semantic alignment.

\noindent\textbf{Temporal Reference Interval.}
We vary the interval \(\delta\) used to construct \(R_{t-\delta}\),
under a separate controlled parameter study.
As shown in Table~\ref{tab:delta_ablation}, increasing \(\delta\)
consistently improves structural fidelity, with diminishing gains beyond
\(\delta=0.15\), while CLIP-E decreases slightly.
This trend further indicates that the reference interval directly controls
the practical trade-off between structural preservation and semantic alignment.
We therefore use \(\delta=0.15\) by default, which captures most of the
structural improvement without further reducing semantic alignment.

\noindent\textbf{Effect of the Monte Carlo Sample Count.}
We vary the number of shared-noise Monte Carlo samples
\(n\in\{1,2,4,8\}\) in a controlled study.
As shown in Table~\ref{tab:mc_ablation}, increasing \(n\) improves
structural fidelity at the cost of inference time, with diminishing
gains beyond \(n=4\) and only small changes in CLIP-E.
We use \(n=1\) by default for efficient inference and \(n=4\) when
additional structural fidelity is preferred, providing a flexible
quality--efficiency trade-off in practice.

% ============================================================
% Visualization of the Control Process
% ============================================================

\noindent\textbf{Control-Field Visualization.}
Figure~\ref{fig:stable_control_visualization} illustrates how the
reference prior and elliptic regularization reshape the control field.
The raw residual \(R\) contains scattered high-frequency responses,
while \(u_{\mathrm{ref}}=R_{t-\delta}\)
\textcolor{red!95!orange}{provides residual information from a nearby timestep}.
The optimized field \(u^{*}\) attenuates irregular high-frequency
components while preserving spatially coherent editing signals,
resulting in the intended semantic change with improved source
structure preservation.

\section{Conclusion}
\label{sec:discussion_conclusion}

StableCtrl formulates one-step image editing as a regularized control
problem that converts semantic residuals into spatially smooth control
fields.
The resulting elliptic optimality equation admits an explicit spectral
solution, providing a training-free and inversion-free mechanism for
regulating one-step updates.
The control operator attenuates high-frequency residual components,
while the energy, smoothness, and reference terms jointly constrain
updates that cannot be progressively refined through multiple denoising
steps.
Experiments on PIE-Bench demonstrate improved structural fidelity while
retaining semantic editing capability and efficient one-step inference.
Overall, StableCtrl provides a regularized control framework for
stabilizing residual-based one-step image editing.

\noindent\textbf{Limitations.}
StableCtrl nevertheless relies on a local control approximation and an
isotropic smoothness prior.
As a result, performance may degrade particularly for large geometric changes, thin
structures, or inaccurate residual estimates.
Moreover, the current formulation uses fixed regularization parameters
across spatial locations and highly complex editing scenarios, which may limit its
adaptability to spatially heterogeneous edits.
Spatially adaptive regularization, anisotropic control operators, and
trajectory-level control therefore offer promising directions for
future work.
% =========================================================
% Required / recommended ICLR statements
% =========================================================

\subsection*{AI Use Statement}

% This section is REQUIRED by ICLR 2027 and does not count toward
% the main paper page limit.
%
% Replace the text below according to your actual use of generative AI.

In this work, we used generative AI tools for language editing and
assistance with code development. All AI-assisted content, mathematical
derivations, experimental implementations, and generated text were
reviewed and verified by the authors. We take responsibility for the
final content of this work, including text, claims, code, and artifacts
produced with the aid of generative AI.

\subsection*{Ethics Statement}

% Recommended by ICLR 2027.
% Edit or remove the placeholder sentence as appropriate.

This work studies inference-time control for pretrained text-to-image
generative models and does not introduce new training data or collect
human-subject data. The proposed method inherits potential risks and
biases from the underlying pretrained generative models.

\subsection*{Reproducibility Statement}

% Recommended by ICLR 2027.

We provide the complete mathematical formulation, optimization procedure,
and implementation details required to reproduce the proposed method.
Hyperparameter settings, evaluation protocols, and additional experimental
results are provided in the main paper and appendix. Code will be released
upon publication.

% =========================================================
% References
% =========================================================
\bibliography{iclr2027_conference}
\bibliographystyle{iclr2027_conference}

\end{document}